\documentclass[10pt]{article} 
\usepackage[preprint]{tmlr}
\usepackage{amsmath,amsfonts,bm}

\def\eqref#1{equation~\ref{#1}}

\def\1{\bm{1}}

\DeclareMathAlphabet{\mathsfit}{\encodingdefault}{\sfdefault}{m}{sl}
\SetMathAlphabet{\mathsfit}{bold}{\encodingdefault}{\sfdefault}{bx}{n}

\usepackage{hyperref}
\usepackage{url}
\usepackage{graphicx}
\usepackage{subcaption}
\usepackage{xcolor}
\usepackage{booktabs}
\usepackage{multirow}
\usepackage{enumitem}

\setlist[itemize]{topsep=2pt, partopsep=0pt, parsep=0pt, itemsep=2pt}

\title{EgoWhale: High-Throughput Ego2Robot Data Synthesis}

\author{\name Qijun He \email kaikwanho@connect.hku.hk \\
      \addr Department of Data and Systems Engineering \\
      The University of Hong Kong
      \AND
      \name Youcheng Fang \email 12310519@mail.sustech.edu.cn \\
      \addr Department of Computer Science \\
      Southern University of Science and Technology
      \AND
      \name Binghua Ren \email u3678163@connect.hku.hk\\
      \addr Department of Data and Systems Engineering \\
      The University of Hong Kong\\
      \AND
      \name Mingqi Yuan  \\
      \addr The University of Hong Kong
      \AND
      \name Jiayu Chen  \\
      \addr The University of Hong Kong
      }

\def\month{MM}  
\def\year{YYYY} 
\def\openreview{\url{https://openreview.net/forum?id=XXXX}} 

\begin{document}

\maketitle

\begin{abstract}
Egocentric human-manipulation data has been widely used for robot task training due to its easy collection and large scale. However, the graphical gap between human arms and robots has led to worse training performance. To bridge this gap, a pipeline has been built to convert egocentric human data to synthesized robot data, but this serial execution pipeline cannot efficiently and continuously process the large-scale data stream. To establish a sustainable data processing pipeline and accelerate it, we present \textbf{EgoWhale}, a high-throughput pipeline that combines asynchronous pipeline parallelism with GPU-accelerated execution. EgoWhale runs independent stages concurrently, reuses loaded models across episodes, and batches inverse kinematics queries from multiple episodes on the GPU, achieving much higher throughput while maintaining the quality of the synthesized results. We conduct evaluations on three datasets, and the results show that EgoWhale exceeds 100~FPS in end-to-end throughput on an 8-GPU configuration. Compared with the serial Ego2Robot baseline under matched GPU budgets, EgoWhale typically achieves over 6 times higher throughput with equivalent synthesis quality.
\end{abstract}

\section{Introduction}




Recent advances in embodied foundation models have established mature real-robot training paradigms, demonstrating that scaling diverse demonstration data directly drives open-world generalization~\citep{intelligence2025pi05,bjorck2025gr00t}. Sustaining this scaling purely through real-robot teleoperation, however, is constrained by prohibitive hardware and labor costs~\citep{khazatsky2024droid,lin2024datascaling}, while many of the largest real-robot corpora remain proprietary and embodiment-specific~\citep{intelligence2025pi05}. By contrast, egocentric human video provides an economical, hardware-free, and scalable source of physical interaction experience~\citep{grauman2022ego4d,grauman2024egoexo4d}. Because manipulation generalization hinges on scene and object diversity rather than repeated trajectories in fixed setups~\citep{lin2024datascaling}, shifting from scarce, closed-source robot demonstrations toward large-scale egocentric human video has emerged as a promising direction for scaling embodied intelligence~\citep{hoque2026egodex,zheng2026egoscale}.

A growing number of robot learning frameworks leverage egocentric human videos. At the pretraining stage, EgoScale~\citep{zheng2026egoscale} trains a VLA model on over 20,000 hours of action-labeled egocentric video, confirming that downstream robot performance improves consistently as human supervision scales. Moving toward downstream post-training, EgoMimic~\citep{kareer2025egomimic} aligns egocentric human demonstrations with robot trajectories for joint imitation learning, whereas HumanEgo~\citep{wang2026humanego} abstracts hand-to-object interactions into entity-level representations to achieve zero-shot transfer without robot training data. To bridge human motion directly to dexterous actuators, FlashDexRetarget~\citep{lee2026flashdexretarget} converts diverse human interaction trajectories into physically plausible robot motions using a shared reinforcement learning policy. Despite these advances, discrepancies in visual appearance, kinematics, and action space between human and robot remain a fundamental barrier to direct transfer. To address this gap at the data level, Ego2Robot~\citep{wang2026ego2robot} synthesizes robot-aligned visual observations and action labels through a multi-stage pipeline. However, scaling such synthesis to thousands of hours of human video requires chaining compute-intensive stages where naive serial execution incurs substantial inter-stage stalls and underutilizes hardware. This motivates principled pipeline parallelization and node-level optimization.

In this work, we introduce \textbf{EgoWhale}, a highly parallel pipeline for converting egocentric human episodes into synthetic robot demonstrations. We treat egocentric data collection and manual semantic annotation as a separate node outside EgoWhale. It therefore takes egocentric human videos with hand-pose annotations as input. The resulting robot demonstrations can preserve the task semantics specified in the original human-provided annotations. Building on Ego2Robot, EgoWhale organizes processing into three concurrent branches that execute asynchronously and converge to the composite node at last. Persistent workers reuse loaded models across episodes, while dependency-aware scheduling overlaps ready tasks across stages and episodes. Within this architecture, we optimize individual nodes through model selection, temporal reuse, and GPU batching, achieving higher throughput and more persistent data processing.

\begin{figure}[t]
    \centering
    \includegraphics[width=\linewidth]{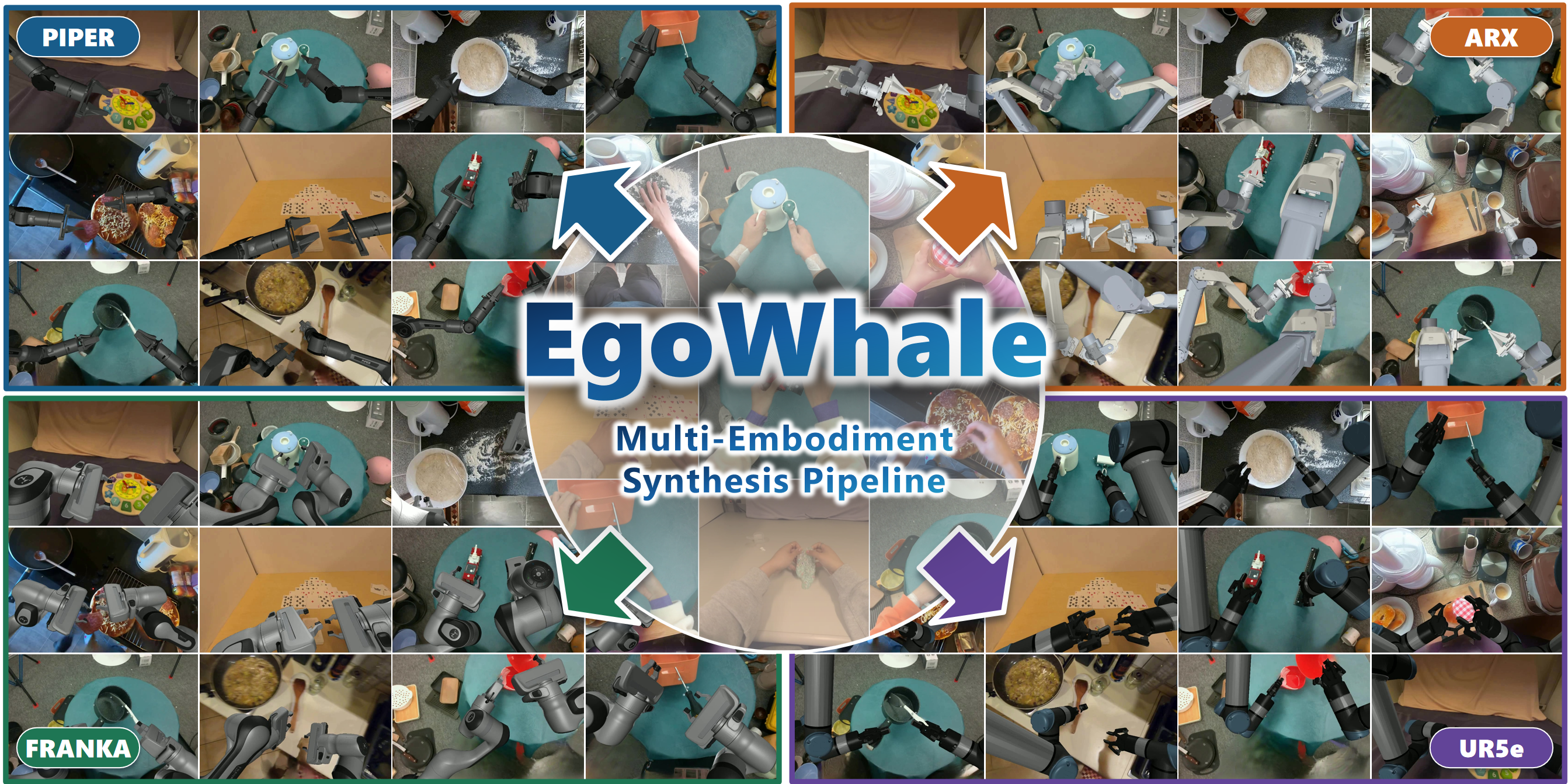}
    \caption{Examples of robot demonstrations synthesized by EgoWhale.}
    \label{fig:data_examples}
\end{figure}

Our contributions are threefold:
\begin{enumerate}[label=\arabic*., leftmargin=2em, labelsep=0.5em, topsep=2pt, partopsep=0pt, itemsep=0.5pt, parsep=0pt]
    \item \textbf{A high-throughput synthesis pipeline.}
    We develop a batched, highly parallel execution architecture for data conversion from egocentric human videos to synthesis robot videos, achieving a system throughput of more than 100~FPS on configurations equipped with eight NVIDIA RTX 4090 GPUs.
    \item \textbf{Targeted node optimizations.}
    We optimize individual processing stages and compare them against established baselines, evaluating throughput gains and their effects on the quality of synthesized observations and robot motion.
    \item \textbf{Evaluation across datasets and frameworks.}
    We extend our experiments to multiple public datasets and open-source frameworks to assess EgoWhale's efficiency and the quality of its generated demonstrations beyond a single data source or experimental setting.
\end{enumerate}

\section{Related Work}
\subsection{Robot Data Synthesis from Egocentric Human Videos}
To reduce reliance on costly teleoperation, a line of work converts egocentric human videos into robot-executable observations and actions. Visual editing methods bridge the embodiment gap by removing the human and rendering a robot in its place. Phantom~\citep{lepert2025phantom} estimates hand poses, inpaints the human arm, and overlays a rendered robot manipulator, enabling zero-shot deployment of policies trained only on edited human videos in unseen real-world scenes. Masquerade~\citep{lepert2026masquerade} scales this recipe to in-the-wild egocentric videos and bimanual tasks; combined with real robot data, its edited clips pretrain future 2D keypoint prediction and provide auxiliary supervision, improving generalization to unseen environments. Beyond image-space editing, EgoEngine~\citep{liu2026egoengine} targets high-DoF dexterous manipulation, building an object-centric digital twin and refining trajectories in simulation to jointly synthesize consistent robot videos and executable actions that transfer to real hardware without real robot demonstrations. These methods prioritize synthesized data fidelity, while end-to-end pipeline throughput remains largely unaddressed. Our work targets this aspect, enabling high-throughput synthesis at the full-pipeline level.


\subsection{Robot Learning from Egocentric Human Videos}
Egocentric human data offers scalable interaction experience for direct policy learning and pretraining. For dexterous humanoid control, Ego-Pi~\citep{kim2026egopi} adapts pretrained gripper-based VLAs through shared action representations, depth-aware visual guiding keypoints, and interleaved bimanual action tokens, enabling high-level task semantics and skill composition to transfer without corresponding robot demonstrations. At a larger scale, ACE-Ego-0~\citep{li2026aceego0} unifies multi-embodiment robot data, simulation rollouts, and 1.48K~hours of pseudo-action-labeled egocentric videos across more than 6.0K total hours in a shared camera-space action representation with a reliability-aware objective for VLA pretraining and real-world bimanual transfer. Concurrent industry reports follow a similar trajectory: Dyna-2~\citep{dyna2026dyna2} pretrains a world-action model on over a million hours of egocentric video, and GEN-1.5~\citep{generalist2026gen15} demonstrates one-shot adaptation in-context from large-scale physical experience pretraining. As large-scale pretraining demands ever more data, EgoWhale complements these policy-learning efforts by providing high-throughput synthesis infrastructure that converts egocentric human videos into embodiment-aligned robot demonstrations at scales suited for VLA pretraining.


\begin{figure}[t]
    \centering
    \includegraphics[width=\linewidth]{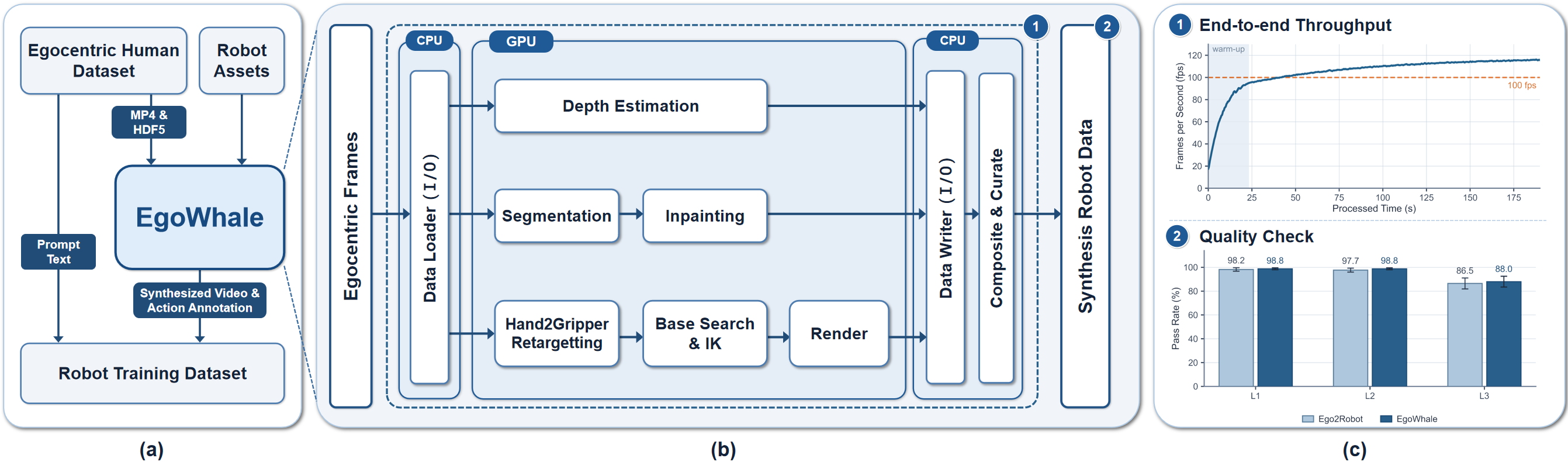}
    \caption{\textbf{The architecture of EgoWhale.} (a) EgoWhale receives egocentric human videos with hand labels, and outputs synthesized robot demonstrations; (b) we use 7 separate nodes to describe the data synthesis. The nodes are executed asynchronously, and they are mostly placed on GPU for acceleration; (c) the final results show that the pipeline achieves over 100~FPS at steady state while maintaining output quality.}
    \label{fig:architecture}
\end{figure}

\section{EgoWhale Implementation}
\label{sec:method}

\subsection{Architecture}
\label{sec:architecture}

EgoWhale is a continuous, high-throughput synthesis pipeline that transforms egocentric human manipulation episodes into synthetic robot demonstrations. As shown in Figure~\ref{fig:architecture}(a), it ingests hand-labeled egocentric videos alongside target robot assets to generate multi-embodiment robot videos, which pair with inherited task prompts to form training datasets for robot learning. Accordingly, EgoWhale focuses strictly on data transfer and synthesis, decoupling upstream data collection and semantic annotation as well as downstream quality assessment and policy training as independent tasks.

Whereas prior pipelines execute stages strictly in series, incurring inter-stage stalls and frequent I/O transfers that hinder continuous streaming over thousands of hours of video, EgoWhale restructures the 7-node workflow into a dependency-aware directed acyclic graph (Figure~\ref{fig:architecture}b). Specifically, upstream computation is decoupled into three concurrent, data-independent branches: scene depth estimation (Depth), human-arm removal (Segment and Inpaint), and robot-arm synthesis (Hand-to-Gripper, Base+IK, and Render), whose outputs converge at a unified composite node. By overlapping concurrent branches within each episode alongside pipelined stages across consecutive episodes, this architecture eliminates serial blocking and sustains high-throughput synthesis.

Beyond stage-level concurrency, EgoWhale minimizes cross-device transfer overhead by consolidating all six upstream compute-intensive nodes onto the GPU (Figure~\ref{fig:architecture}b). Unlike conventional heterogeneous pipelines where geometric and graphics stages (e.g., IK and Render) fall back to the CPU, causing repeated host-to-device copies, synchronization barriers, and hardware stalls, keeping intermediate tensors and kinematic states GPU-resident restricts device-to-host transfer to a single handoff at the final composition boundary. This partitioning relieves I/O pressure, maximizes sustained GPU utilization, and lays the foundation for the node-level optimizations in Section~\ref{sec:node_configuration}.

\subsection{Node Configuration}
\label{sec:node_configuration}

In addition to parallelizing the entire pipeline, we apply node-oriented optimizations to improve processing performance. For these optimizations, we focus on the trade-off between inference speed and generation quality. Specifically, we move most processing steps to the GPU to enable batched data processing and parallel computation, and adopt a more memory-efficient framework to reduce GPU memory usage while preserving video quality. We optimize the \texttt{Segment}, \texttt{Inpaint}, and \texttt{Base+IK} nodes. The synthesis pipeline takes egocentric manipulation videos with hand-pose annotations as input; for videos without hand annotations, we provide a hand Reconstruction node to re-estimate hand poses.

\subsubsection{Action alignment}

\paragraph{Hand-to-Gripper Retargeting.}
In this node, the input hand poses will be transferred to vectors demonstrating the approximated position and direction of the endpoints of the robot arms. We followed the design of Ego2Robot~\citep{wang2026ego2robot} for this node, but in the code implementation, we combine both \texttt{Hand-to-Gripper} and \texttt{Base+IK} into one action actor, so the retargeting results can be directly input to the base search procedure.

\begin{figure}[t]
    \centering
    \includegraphics[width=0.7\linewidth]{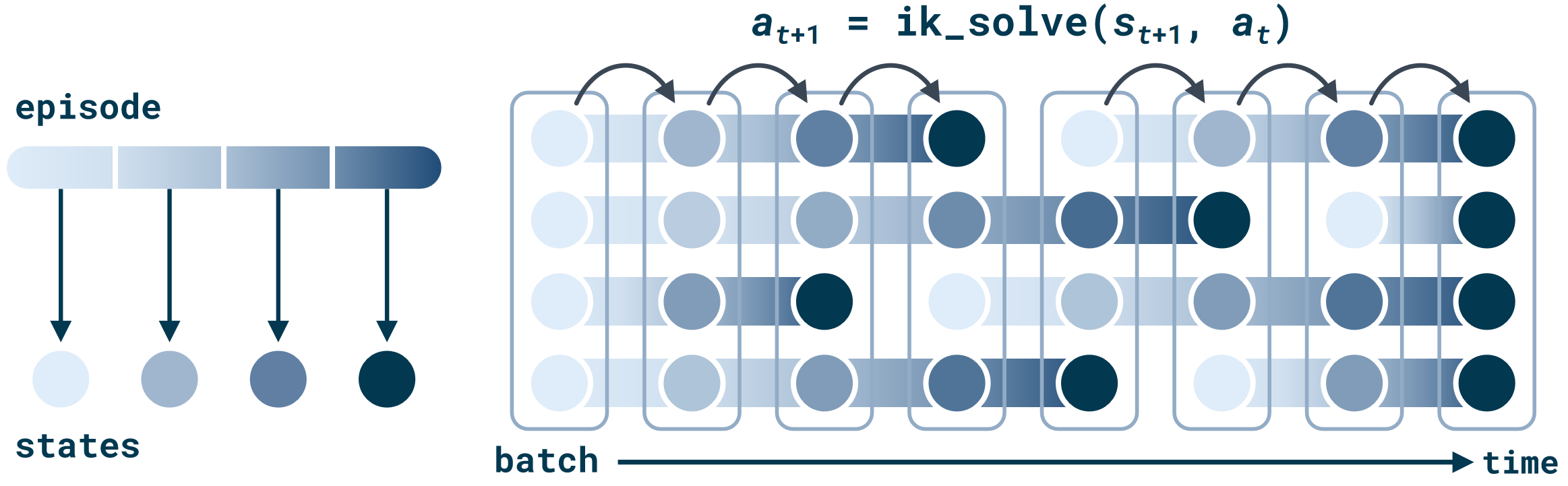}
    \caption{\textbf{CuRobo-based IK.} Batch multiple episodes for faster computation, and build a pipeline that continually processes ego data~\citep{curobo_v2_fast}.}
        \label{fig:batch_ik}
\end{figure}

\paragraph{Base Search and IK.}
The base search process follows the Ego2Robot design, but we generate fewer candidates to balance throughput and quality. In addition, the original MuJoCo-based IK slows down this node, so we replace it with a cuRobo-based solver to process both the key frames and the whole episode to fully use the GPU. As shown in Figure~\ref{fig:batch_ik}, we allow multiple active episodes to batch together for solving IK, and allow episodes of different lengths to dequeue asynchronously. As one episode finishes, the scheduler fills its slot with ready episodes. Batching exposes more independent IK queries to GPU parallelism, and refilling slots limits idle capacity when episodes have different lengths. We process frames in order within each episode and initialize each solve with the previous joint configuration to encourage continuity across frames. 

\paragraph{Hand Reconstruction.}
If hand poses are not provided, this node estimates 21 3D keypoints per hand with WiLoR~\citep{potamias2024wilor} and serves as an extra node. The estimated camera intrinsics are used to refine hand depth and export camera-frame trajectories for downstream mapping, while a temporal refinement step filters detections using segmentation masks. Because this node substantially reduces pipeline throughput, we suggest providing data with hand labels and disabling this compensation scheme.

\subsubsection{Visual alignment}

\paragraph{Segmentation.}
The initial design uses SAM~3~\citep{carion2025sam3segmentconcepts} for every frame inference, which can be more precise but time-consuming. Therefore, we combine sparse segmentation using SAM~3 with dense mask propagation using Cutie~\citep{cheng2024putting}. We run SAM~3 with bf16 mixed precision on every tenth frame of each clip and use the resulting foreground masks to refresh Cutie's tracking state. Cutie propagates the masks through the intervening frames, operating at a short-side resolution of 480 pixels for high-resolution inputs. This reduces the cost of segmentation and propagation while providing a mask for every frame, which we resize to the input resolution for inpainting.

\paragraph{Inpainting.}
The original Propainter for the inpainting task is also cumbersome and resource-intensive~\citep{zhou2023propainter}. We optimize it to ROI-ProPainter and then adopt STTN~\citep{zeng2020learning} as the default backend to avoid explicit optical flow estimation and completion, thereby reducing memory usage and accelerating the process.
\begin{itemize}
    \item \textbf{ROI-ProPainter.}
    Rather than running ProPainter on the entire frame, we compute a shared bounding box around the union of the masks in each video segment and add a margin for context. Using the same crop across frames preserves a consistent coordinate system for optical flow while reducing the number of pixels processed. We batch crops with matching spatial dimensions and sequence lengths, and transfer frames to the GPU before normalization.

    \item \textbf{STTN.}
    While ROI-Propainter has saved GPU memory for faster processing, it's still resource-intensive and slows down the processing efficiency of the pipeline. Therefore, we adopt STTN, which reconstructs masked regions from neighboring and reference frames through spatiotemporal attention rather than explicit optical flow. In our implementation, we widen the local windows and space their centers farther apart, preserving local temporal context while reducing how often the same frame is reconstructed. We also cap the number of reference frames per window to bound the attention workload and transfer higher-resolution frames in chunks to limit peak GPU memory.
\end{itemize}

\paragraph{Depth Estimation.}
We adopt Depth Anything 3 (DA3)~\citep{depthanything3} for depth estimation. It's an open-source framework with different scales and precisions. We cross-validated the three scales and two precisions, and finally used GIANT-fp32 in end-to-end tests to assess the trade-off.

\section{Experiments}
\label{sec:exp}

We evaluate EgoWhale on processing throughput and the quality of its synthesized demonstrations. Our experiments examine the gains from parallel execution, the contribution of individual node optimizations, and their effects on visual and motion quality. Specifically, we address the following questions:

\begin{itemize}
    \item \textbf{Q1:} How much throughput improvement can EgoWhale achieve by parallelizing nodes and increasing GPU usage? (Figure~\ref{fig:system_throughput})
    \item \textbf{Q2:} Can EgoWhale maintain the quality of synthesized data while increasing throughput? (Figure~\ref{fig:quality_exam})
    \item \textbf{Q3:} How does node-wise optimization improve throughput while maintaining the quality of synthesized data? (Figure~\ref{fig:segmentation} to~\ref{fig:depth})
\end{itemize}

\subsection{Experimental Setup}

\paragraph{Dataset Selection.}
Following the work of~\citet{wang2026ego2robot}, we selected EgoDex~\citep{hoque2026egodex} as the main development dataset. In the deliverable version of EgoWhale, we chose episodes from EgoDex, TACO~\citep{liu2024taco}, and ViTRA~\citep{li2026scalable} to illustrate the performance of our pipeline. To align with the data requirements for robot learning, we clipped videos from all three datasets into fixed-length segments of 48 frames each. In the comparison experiments, we tested on 500 samples of 48-frame episodes on each of the 3 datasets. We standardized the frame rate across all three datasets to 30~FPS.

\paragraph{Baselines and Evaluation Protocol.}
We evaluate EgoWhale at both the end-to-end system level and the individual node level. Across all experiments, processing efficiency is measured by throughput in frames per second (FPS), defined as successfully processed frames divided by elapsed wall-clock time.

System-level evaluation compares EgoWhale against a serial Ego2Robot baseline (sequential stage execution with full access to the available GPUs) across 4$\times$L20, 4$\times$RTX\,4090, and 8$\times$RTX\,4090 setups (hardware allocation details in Appendix~\ref{app:config}). Alongside end-to-end FPS, we report demonstration acceptance rates under Ego2Robot's three-tier quality metrics where L1 and L2 verify geometric validity and motion quality, while L3 checks semantic alignment between synthesized videos and source task instructions. (More detail of quality check in Appendix~\ref{app:quality-curation})

Node-level evaluation isolate each optimized module on a single RTX\,4090 under controlled inputs:
\begin{itemize}
  \item \textbf{Segmentation:} Compares our 10-frame-stride SAM\,3 (bf16) + Cutie propagation against full-frame SAM\,3 (bf16) and SAM\,3 (fp32) + Cutie on FPS, agreement with full-frame fp32 SAM\,3 reference masks (IoU, boundary F-score), and cross-frame temporal consistency IoU.
  \item \textbf{Inpainting:} Compares ROI-ProPainter and flow-free STTN against full-frame ProPainter on identical frames and masks using FPS, PSNR, LPIPS, and FID.
  \item \textbf{Base + IK:} Compares our batched cuRobo solver~\citep{curobo_v2_fast} against MuJoCo-based IK using FPS, end-effector position/orientation RMSE (mm/degree), and action smoothness calculated by mean squared Euclidean arm-joint displacement between valid consecutive frames.
  \item \textbf{Depth:} Sweeps Depth Anything\,3 model scales (GIANT, LARGE, BASE) and numerical precisions (bf16, fp32) on FPS and the 3D spatial spread of depth projection, noted as hand-joint dispersion.
\end{itemize}

\subsection{Results Analysis}

\begin{figure}[!ht]
    \centering
    \includegraphics[width=0.95\linewidth]{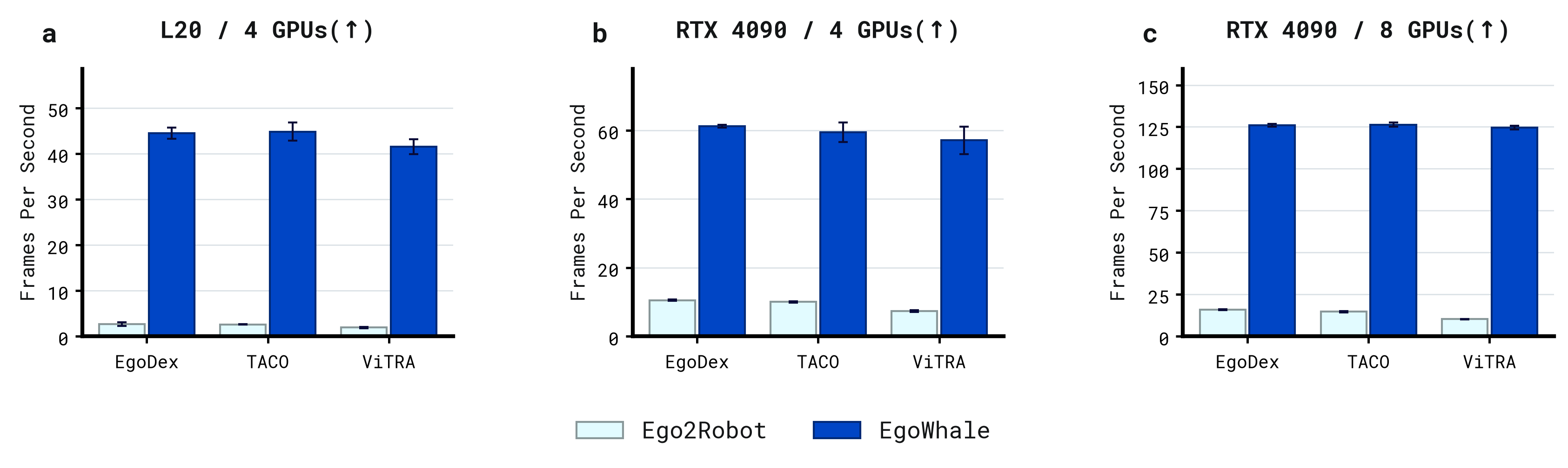}
    \vspace{-0.6em}
    \caption{\textbf{End-to-end synthesis throughput.} Serial Ego2Robot and parallel EgoWhale are compared on EgoDex, TACO, and ViTRA using \textbf{(a)} 4$\times$ L20 GPUs, \textbf{(b)} 4$\times$ RTX~4090 GPUs, and \textbf{(c)} 8$\times$ RTX~4090 GPUs. EgoWhale processes more frames per second in all groups.}
    \label{fig:system_throughput}
\end{figure}

\paragraph{System Throughput (Q1).}
Figure~\ref{fig:system_throughput} shows that EgoWhale consistently outperforms the serial Ego2Robot pipeline across all three datasets and hardware configurations, achieving over $6\times$ higher throughput under matched GPU budgets, specifically about $15\times$ higher on the $4\times$ L20 group. This performance gain directly validates the combined impact of the two core architectural optimizations introduced in Section~\ref{sec:architecture}. First, migrating compute-intensive stages that originally ran on the CPU onto the GPU substantially accelerates per-node computation and eliminates CPU bottlenecks. Second, executing pipeline nodes asynchronously enables egocentric data to stream and be processed continuously across stages, avoiding the idle time in serial execution where resources are locked to one stage at a time. Furthermore, when scaling from four to eight RTX~4090 GPUs (Figures~\ref{fig:system_throughput}), EgoWhale achieves near-linear scaling as more than doubling throughput from about 60 to 120 frames per second, but Ego2Robot exhibits diminishing throughput, further widening the performance gap. Overall, these results confirm that jointly coupling all-in-GPU node acceleration with asynchronous pipeline parallelism is essential for maximizing the end-to-end synthesis pipeline.

\begin{figure}[!ht]
    \centering
    \includegraphics[width=0.95\linewidth]{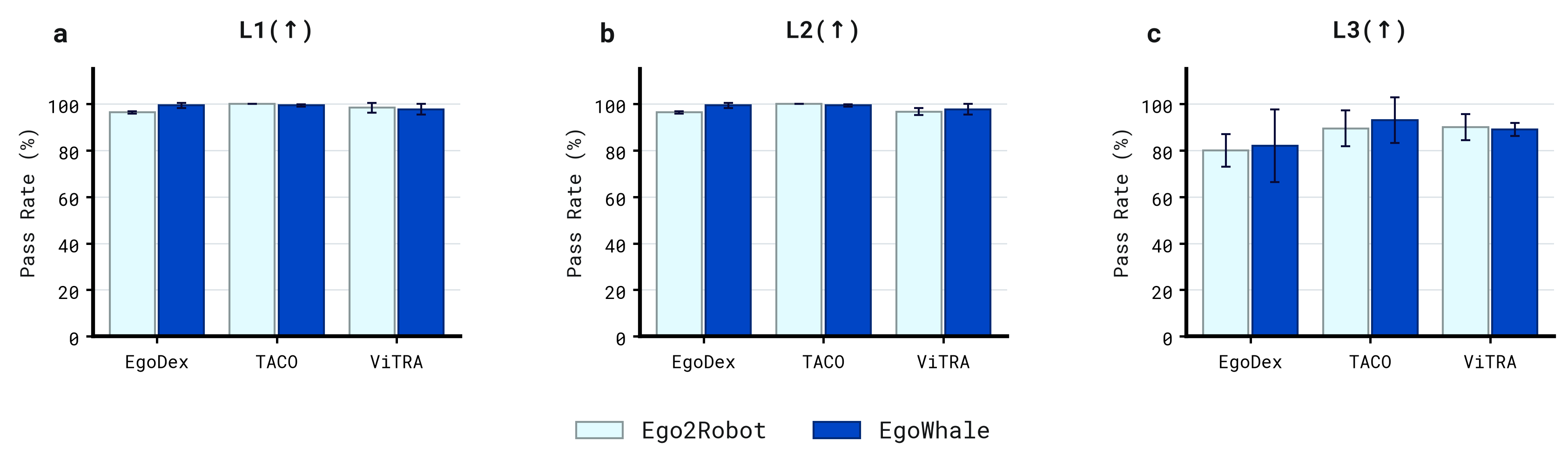}
    \vspace{-0.6em}
    \caption{\textbf{Quality-check pass rates for synthesized results.}
\textbf{(a)}~\textbf{L1} checks geometric validity and robot visibility.
\textbf{(b)}~\textbf{L2} detects statistical motion anomalies.
\textbf{(c)}~\textbf{L3} evaluates semantic consistency between the synthesized videos and task instructions.}
    \label{fig:quality_exam}
\end{figure}

\paragraph{Quality examinations (Q2).}
Figure~\ref{fig:quality_exam} compares the quality-check pass rates between EgoWhale and Ego2Robot on the 3 datasets. From L1 to L3, our pipeline achieves corresponding scores compared to Ego2Robot, indicating that the results obtained from EgoWhale have high geometric robustness and semantic consistency. Overall, these results show that EgoWhale increases synthesis throughput while maintaining its output quality.

\begin{figure}[!ht]
    \centering
    \includegraphics[width=\linewidth]{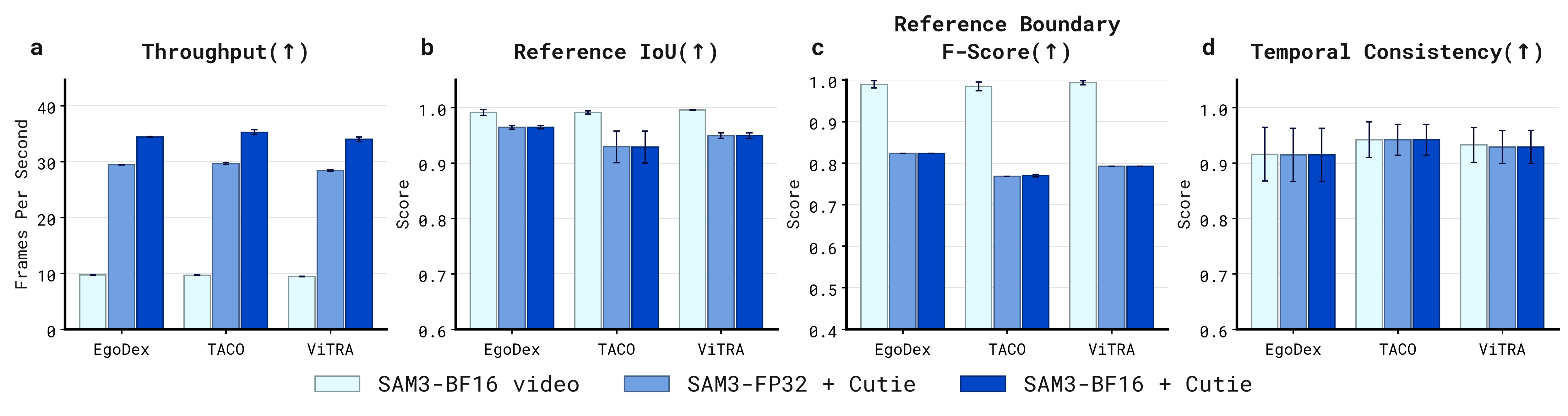}
    \vspace{-0.6em}
        \caption{\textbf{Segmentation throughput and mask quality.}
We compare the bf16 SAM~3 video predictor with two hybrid configurations that use sparse SAM~3 image predictions and Cutie propagation. The hybrid configurations differ in SAM~3 inference precision(bf16 or fp32).
\textbf{(a)}~Throughput in frames per second.
\textbf{(b)}~Reference IoU.
\textbf{(c)}~Reference boundary F-score.
\textbf{(d)}~Temporal consistency IoU.
Panels (b) and (c) use the same reference masks generated with SAM~3 in fp32.}
    \label{fig:segmentation}
\end{figure}

\paragraph{Segmentation optimization (Q3).}
Figure~\ref{fig:segmentation} shows that sparse SAM~3 image inference with Cutie propagation in bf16 achieves nearly 4 times the throughput over SAM~3 full-frame prediction, while retaining high reference agreement and temporal consistency. Although the reference boundary F-score decreases relative to full-frame SAM~3, it can be attributed to the SAM-Cutie loss rather than a quality difference, because the reference scores are based on SAM~3-fp32 full-frame predictions. The comparable reference IoU indicates that the masks remain spatially consistent with the reference. The ignorable differences in temporal consistency further suggest that propagation preserves mask stability between keyframes. In comparison to the precision between fp32 and bf16, using the former in the hybrid configuration yields nearly identical quality scores at lower throughput, suggesting the observed differences primarily arise from the segmentation strategy rather than numerical precision. Together, these results favor sparse inference and propagation as an efficient configuration with limited changes in the measured mask quality.

\begin{figure}[!ht]
    \centering
    \includegraphics[width=\linewidth]{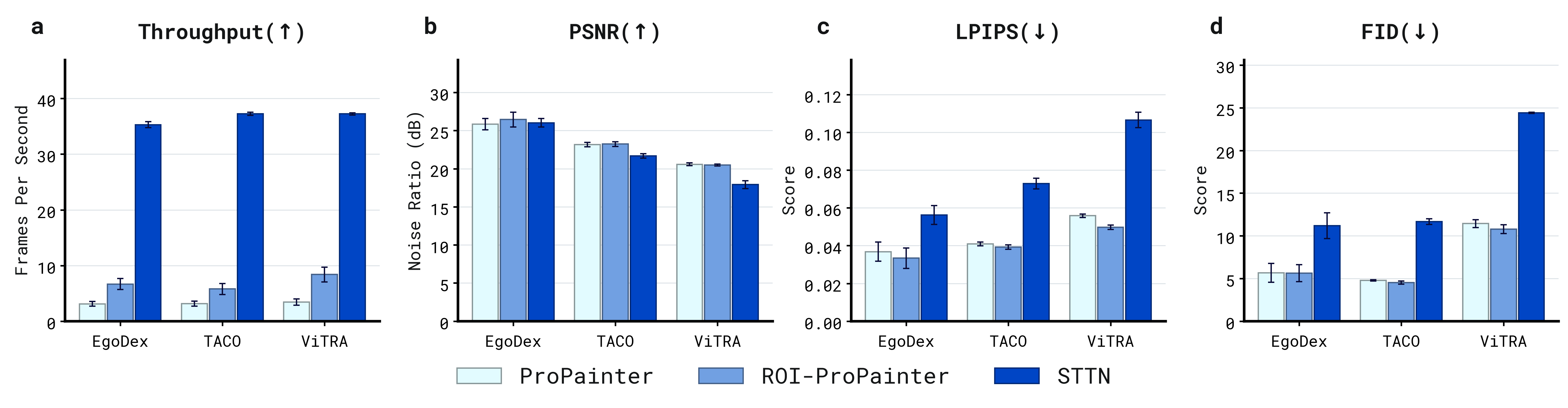}
    \vspace{-0.8em}
    \caption{\textbf{Inpainting throughput and quality metrics.} Original ProPainter, ROI-ProPainter, and STTN are compared on EgoDex, TACO, and ViTRA. \textbf{(a)}~Throughput.
\textbf{(b)}~Peak signal-to-noise ratio (PSNR).
\textbf{(c)}~Learned perceptual image patch similarity (LPIPS).
\textbf{(d)}~Fr\'echet inception distance (FID). STTN achieves the highest throughput ($34.96$--$37.46$~FPS), while ROI-ProPainter yields the lowest LPIPS and FID on all three datasets.}
    \label{fig:inpaint}
\end{figure}

\paragraph{Inpainting optimization (Q3).}

Figure~\ref{fig:inpaint} shows that STTN achieves the highest throughput across all three datasets, at about 35 to 37 FPS. ROI-ProPainter also achieves a higher throughput than the original ProPainter, with little change in PSNR. This shows that cropping to the region of interest can speed up ProPainter while preserving pixel-level reconstruction quality under this measure. ROI-ProPainter has the lowest LPIPS and FID on all three datasets, followed by original ProPainter and then STTN. The lowest LPIPS and FID show an advantage that ROI-ProPainter make a more realistic hand removal, while STTN trade the truth of the background with an extremely high processing speed. Overall, STTN is preferable when throughput is the priority, while ROI-ProPainter offers a faster alternative to the original ProPainter with better perceptual quality scores.

\begin{figure}[!ht]
    \centering
    \includegraphics[width=\linewidth]{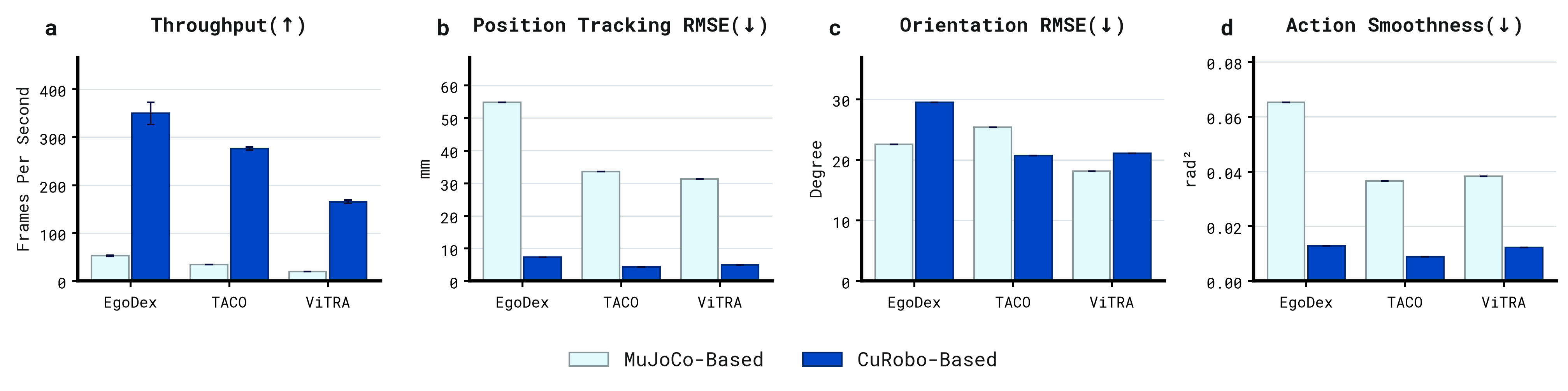}
    \vspace{-0.6em}
    \caption{\textbf{Throughput and motion quality of Base IK.}
MuJoCo-based and cuRobo-based solvers are compared on EgoDex, TACO, and ViTRA.
\textbf{(a)}~Throughput (frames per second).
\textbf{(b)}~End-effector position tracking RMSE (mm).
\textbf{(c)}~End-effector orientation tracking RMSE (degrees).
\textbf{(d)}~Action smoothness, measured as the mean squared change in joint configurations between consecutive frames ($\mathrm{rad}^2$).}
    \label{fig:base_ik}
\end{figure}

\paragraph{Base-IK optimization (Q3).}
Figure~\ref{fig:base_ik} shows that the cuRobo-based implementation achieves higher throughput than the MuJoCo-based implementation on all three datasets. On EgoDex, throughput rises from approximately 50~FPS to 350~FPS, corresponding to a sevenfold increase. The cuRobo-based implementation also achieves lower position RMSE and lower frame-to-frame joint displacement (i.e., smoother actions) across all three datasets, indicating that cuRobo-based IK makes full use of previous state and does not trigger joint jumps. On EgoDex, position RMSE drops from approximately 55~mm to 7~mm, and the action smoothness score drops from approximately $0.065$ to $0.013~\mathrm{rad}^2$, indicating smaller frame-to-frame changes in joint angles. Orientation tracking follows a dataset-dependent pattern, but the differences are subtle. On TACO, orientation RMSE decreases from approximately $25^\circ$ to $21^\circ$, while it increases on EgoDex and ViTRA. Overall, the cuRobo-based implementation improves throughput and position tracking and reduces frame-to-frame changes in joint angles across all three datasets.

\begin{figure}[!ht]
    \centering
    \includegraphics[width=\linewidth]{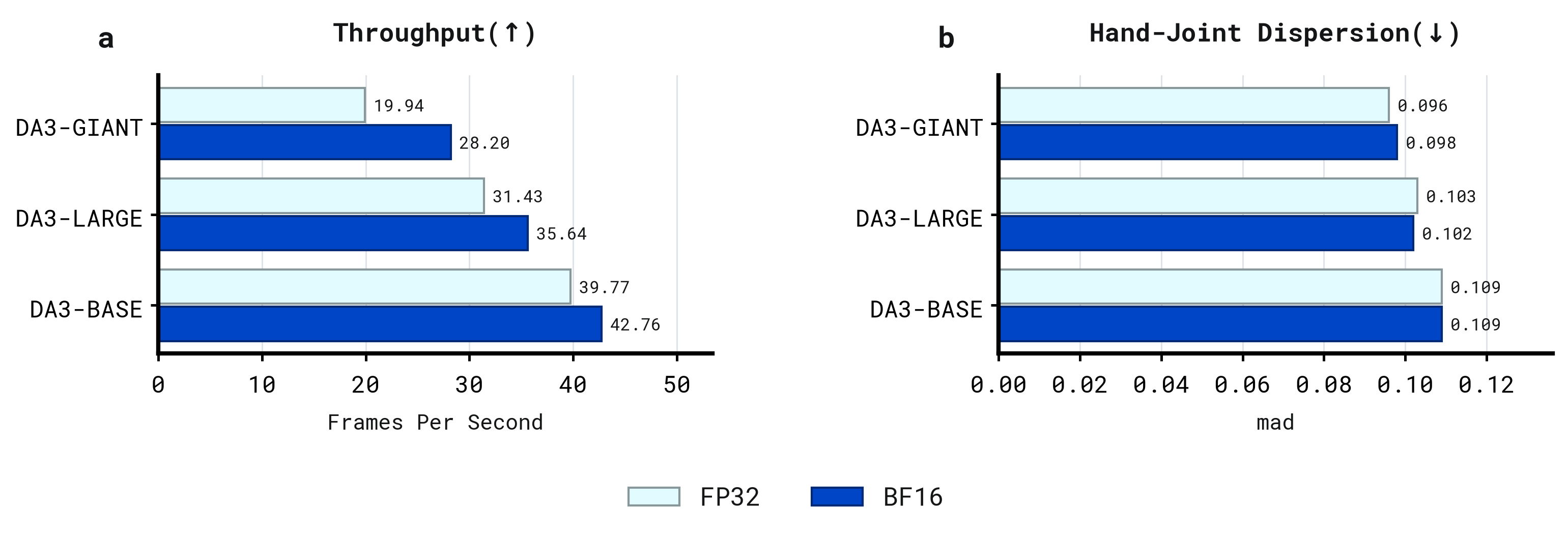}
    \vspace{-0.6em}
    \caption{\textbf{Depth estimation throughput and accuracy.} DA3-GIANT, LARGE, and BASE cross-verified with autocast precision of fp32/bf16. \textbf{(a)}~Throughput (frames per second). \textbf{(b)}~Hand joint dispersion (mad)}
    \label{fig:depth}
\end{figure}

\paragraph{Depth cross-verification (Q3).} Figure~\ref{fig:depth} shows that as the DA3 model scale increases or the precision becomes higher, the throughput decreases but the hand joint dispersion goes down. This result is consistent with the expected trade-off between speed and accuracy and provides a reference for practical scenarios. We finally choose DA3-GIANT with fp32 precision in EgoWhale due to comprehensive consideration of the output realness and the processing speed.

\section{Conclusion}
In order to achieve large-scale and continuous synthesis of egocentric human data into robot data, we presented EgoWhale, a high-throughput pipeline that activates all nodes to work asynchronously through three parallel paths, enabling persistent and concurrent processing. It combines sparse bf16 SAM~3 inference with Cutie mask propagation, uses STTN for video inpainting, and batches cuRobo inverse kinematics across episodes to accelerate inner nodes. Across three different datasets of egocentric human data, EgoWhale achieved higher end-to-end throughput than the serial Ego2Robot baseline under all three tested GPU configurations and produced demonstrations that performed well in our quality evaluation. We hope EgoWhale's high synthesis throughput will help teams in industry and academia convert egocentric human videos into robot demonstrations more efficiently, allowing them to process larger video collections in less time.

\clearpage\newpage


\bibliography{main}
\bibliographystyle{tmlr}

\clearpage\newpage
\appendix

\section{Detailed Configurations}
\label{app:config}

As shown in Section~\ref{sec:method} and Section ~\ref{sec:exp}, we test the pipeline system on 8$\times$ RTX 4090 GPUs and also suggest using 4$\times$ or 8 $\times$ GPUs to run EgoWhale. Here we provide some of our device configurations and hyperparameter choices. Test groups of the Ego2Robot baseline using the same number of GPUs for one-node processing.

\begin{table*}[!h]
  \centering
  \caption{Host hardware specifications and per-module GPU/CPU resource allocation for 4$\times$ and 8$\times$RTX\,4090 deployments. Each \texttt{Feed} actor reserves 2 logical CPUs; all other actors (including GPU actors) reserve 1 CPU each.}
  \label{tab:hardware}
  \footnotesize
  \setlength{\tabcolsep}{5pt}
  \renewcommand{\arraystretch}{1.14}
  \begin{tabular}{@{}llcc@{}}
    \toprule
    \textbf{Module} & \textbf{Hardware Config} & \textbf{4$\times$RTX\,4090} & \textbf{8$\times$RTX\,4090} \\
    \midrule
    \multirow{3}{*}{\textbf{Host}}
      & GPU (48\,GB VRAM) & 4$\times$RTX\,4090 & 8$\times$RTX\,4090 \\
      & CPU & \multicolumn{2}{c}{Intel(R) Xeon(R) Platinum 8457C (96C / 192T)} \\
      & Host RAM & \multicolumn{2}{c}{503\,GiB} \\
    \midrule
    \multirow{2}{*}{\textbf{Segment}}
      & GPUs / Actors & 1 / 4 & 2 / 6 \\
      & GPU Share per Actor & 0.25 & 0.33 \\
    \midrule
    \multirow{2}{*}{\textbf{Inpaint}}
      & GPUs / Actors & 1 / 1 & 2 / 2 \\
      & GPU Share per Actor & 1.00 & 0.80 \\
    \midrule
    \multirow{2}{*}{\textbf{Depth}}
      & GPUs / Actors & 2 / 2 & 4 / 4 \\
      & GPU Share per Actor & 0.90 & 1.00 \\
    \midrule
    \multirow{2}{*}{\textbf{Action (IK)}}
      & Shared GPUs / Actors & 2 (\texttt{Depth}) / 2 & 2 (\texttt{Inpaint}) / 4 \\
      & GPU Share per Actor & 0.10 & 0.10 \\
    \midrule
    \multirow{2}{*}{\textbf{Render}}
      & EGL Host GPUs & \texttt{Depth} (2) & \texttt{Inpaint} (2) \\
      & Actors / CPUs & 8 / 8 & 8 / 8 \\
    \midrule
    \textbf{Composite}
      & Actors / CPUs & 8 / 8 & 8 / 8 \\
    \midrule
    \multirow{2}{*}{\textbf{I/O Pools}}
      & Visual Feed / Write Actors & 21 / 7 & 36 / 12 \\
      & Action Read / Write Actors & 2 / 2 & 4 / 4 \\
    \midrule
    \textbf{Total}
      & GPUs / Actors / CPUs & 4 / 57 / 78 & 8 / 88 / 124 \\
    \bottomrule
  \end{tabular}
\end{table*}

\begin{table*}[!h]
    \centering
    \caption{Hyper-parameters on each node in system tests for 4$\times$ and 8$\times$RTX\,4090 deployments. The number of episodes represents per-dataset samples. For more detailed configurations, refer to the EgoWhale open-source repository.}
    \label{tab:hyperparam}
    \footnotesize
  \setlength{\tabcolsep}{5pt}
  \renewcommand{\arraystretch}{1.14}
  \begin{tabular}{@{}llcc@{}}
    \toprule
    \textbf{Module} & \textbf{Parameter} & \textbf{4$\times$RTX\,4090} & \textbf{8$\times$RTX\,4090} \\
    \midrule
    \multirow{2}{*}{\textbf{Data}}
      & Piece frame & 25/\textbf{48}/60 & 25/\textbf{48}/60 \\
      & Tested episodes & 1000/\textbf{500}/200 & 1000/\textbf{500}/200 \\
    \midrule
    \multirow{2}{*}{\textbf{Depth}}
      & Frames per forward & 96 & 144 \\
      & Window & 1 & 1 \\
    \midrule
    \multirow{2}{*}{\textbf{Action(IK)}}
      & Base candidates & 81 ($3\times 3\times3\times3$) & 135 ($5\times3\times3\times3$) \\
      & Batch size (PiPer) &  5184 ($32\times 81\times 2$) & 8640 ($32\times 135\times 2$) \\
    \midrule
    \textbf{I/O}
      & Queue per lane & 8 & 8 \\
    \midrule
    \textbf{Memory}
      & Inflight & 192 & 192\\
    \bottomrule
  \end{tabular}
  \begin{enumerate}[label=\arabic*., leftmargin=10em, labelsep=0.5em,
                    topsep=2pt, partopsep=0pt, itemsep=0.5pt, parsep=0pt]
    \item Bold entries indicate the final choice used to obtain the results
      in Figure~\ref{fig:system_throughput} and Figure~\ref{fig:quality_exam}.
    \item The number of base candidates increases along the $x$-axis on
      8$\times$\,GPU deployments.
    \item Batch size $=$ parallel episodes $\times$ candidates
      $\times$ number of bases.
  \end{enumerate}
\end{table*}

\section{Quality Curation Details}
\label{app:quality-curation}

We follow the three-level quality assessment framework of
Ego2Robot~\citep{wang2026ego2robot}. For Figure~\ref{fig:quality_exam}, we pair
outputs from the same source episode and use the same bimanual Piper model,
camera parameters, and hand references for both pipelines.

\paragraph{L1 (Geometric Validity and Robot Visibility).}
We replay the saved trajectories in MuJoCo and check end-effector tracking
against grasp centers reconstructed from the source hand annotations, with a
tolerance of $0.05\,\mathrm{m}$. More than one cross-arm contact or robot-mask
coverage above $70\%$ invalidates a frame. We remove short valid runs adjacent
to invalid frames using a duration threshold of approximately $0.3\,\mathrm{s}$.
Episodes with no usable hand reference are unscorable. Scorable episodes pass
L1 when fewer than $60\%$ of their frames are invalid.

\paragraph{L2 (Statistical Motion Anomalies).}
We test raw actions and absolute first- through third-order finite differences
of states and actions over consecutive L1-valid frames, with motion features
normalized to 30~FPS. We calibrate the thresholds on 400 bimanual Piper
trajectories generated by Ego2Robot from EgoDex. For each feature dimension,
we extend the interval between the 1st and 99th percentiles by three times its
width on each side. Raw actions use both bounds, and absolute differences use
the upper bound. A violation flags the window's final frame. The cumulative
L1+L2 check rejects an episode when L1-invalid frames and frames flagged by L2
together account for at least $60\%$ of its frames.

\paragraph{L3 (Semantic Consistency).}
Qwen3.5-4B scores each composited video at 4~FPS against the source task
instruction, which is shared by both outputs in a pair. The model flags major
mismatches in action, object, target location, or task execution while allowing
proxy objects and minor visual or grasp differences. We use human spot checks to audit L3 judgments across EgoDex, TACO, and ViTRA.

\paragraph{Episode-Level Reporting.}
For cumulative reporting, L1+L2+L3 acceptance requires both a passing L1+L2
decision and a passing L3 verdict. The L3-only rate is computed over episodes
with an L3 verdict.

\end{document}